\pdfoutput=1
\documentclass[conference]{IEEEtran}
\usepackage{times}
\usepackage[numbers,sort&compress]{natbib}
\usepackage{amsmath,amssymb,amsthm}
\usepackage{graphicx,booktabs}
\usepackage{algorithm}
\usepackage{algpseudocode}
\usepackage[table]{xcolor}
\usepackage{microtype}
\usepackage[hidelinks,bookmarks=true]{hyperref}

\definecolor{refbg}{HTML}{F1F5F9}
\definecolor{oursbg}{HTML}{EDF8F4}

\newtheorem{proposition}{Proposition}

\newcommand{\maintitle}{Residual Velocity Steering: Adapting Frozen Flow VLAs Beyond Demonstrations}
\hypersetup{pdftitle={\maintitle},
  pdfauthor={Xinghua Guo, Tianxiao Bao, Xinrong Zheng, Mengyuan Zhang, Shibo He},
  pdfkeywords={flow matching, vision-language-action, few-shot adaptation, out-of-distribution generalization, residual steering}}
\newcommand{\best}[1]{\textbf{#1}}
\newcommand{\runnerup}[1]{\underline{#1}}

\begin{document}
\title{\maintitle}
\author{%
  Xinghua Guo$^{1}$, Tianxiao Bao$^{1}$, Xinrong Zheng$^{1}$, Mengyuan Zhang$^{2}$, and Shibo He$^{1,\dagger}$\\[0.35em]
  {\small $^{1}$Zhejiang University \qquad $^{2}$Beihang University}\\[0.15em]
  {\footnotesize $^{\dagger}$Corresponding author.}
}
\maketitle
\thispagestyle{plain}
\pagestyle{plain}

\begin{abstract}
A few demonstrations often cover only a small part of the workspace in which a robot must act. We study whether a frozen vision-language-action (VLA) policy can use these demonstrations to correct its actions while continuing to respond to the current scene. We introduce Residual Velocity Steering (RVS), a training-free, inversion-free adaptation method for flow-based policies. For each demonstrated action chunk, RVS constructs a straight path between the chunk and a fixed noise sample. At each denoising step, it stores the difference between the known path velocity and the velocity predicted by the frozen policy. At deployment, the current observation selects nearby demonstrations and conditions the policy as it decodes the corrected action chunk. Building the bank requires only forward passes. With three demonstrations per task, RVS achieved 52.4\% mean success across nine distribution shifts on six LIBERO-90 tasks, the highest mean among the frozen methods tested. Applying a residual correction only at the action endpoint reached 49.3\%, and the paired confidence interval for the difference included zero. RVS and LoRA-Dual reached 69.3\% and 65.9\% on tasks with stronger nominal base performance, and 35.6\% and 55.6\% on tasks with weaker base performance. On a Franka FR3 pick-and-place task, adding a three-demonstration residual bank to a task-trained base policy raised success from 9/30 to 22/30 trials across three placement conditions.
\end{abstract}

\section{Introduction}
Flow-based generalist robot policies, such as VLAs and WAMs, have emerged as the dominant paradigm in robot foundation models. Deploying generalist flow policies \cite{pi0,pi05} to new manipulation tasks typically requires collecting tens to hundreds of task-specific demonstrations and fine-tuning model weights. While few-shot adaptation alleviates the data burden, a stark train-test asymmetry remains: demonstrations are typically collected in a \emph{narrow} workspace with a fixed camera, an uncluttered table, and limited variations in object placements. In contrast, deployment often exposes the policy to \emph{broad} and multi-factor distribution shifts across scene layout, camera viewpoints, lighting, and sensor noise (\textbf{OOD-Plus}) \cite{liberoplus}. 

As a widely used parameter-efficient fine-tuning method, LoRA \cite{lora} can adapt pretrained policies to these narrowly distributed demonstrations, but incurs substantial overhead and risks degrading pretrained invariances as well as previously acquired skills. Alternatively, freezing the VLA and retrieving absolute expert actions (\textbf{VINN} \cite{vinn}) preserves pretrained weights, but ties execution to the poses observed in the demonstration, limiting generalization to changes in object layout or scene conditions. This raises a fundamental question: What should the robot retrieve from few demonstrations to correct its behavior while retaining its ability to respond to the scene?

We hypothesize that, within the same phase of a task, the correction required by a pretrained policy exhibits less variation across nearby scenes than the expert action itself. For example, suppose a pretrained policy correctly adjusts its reaching motion to the right in response to a rightward shift in object position but closes the gripper too early. A demonstration collected in the original layout may still provide a useful timing correction, even though its reach is no longer appropriate. This motivates the retrieval of \emph{model-relative residual}: each demonstration records how the expert action differs from the frozen policy’s prediction at that observation. At deployment, the policy generates an action conditioned on the current scene, while the retrieved residual supplies a local correction.

In flow-based robot policies, an action chunk is generated by integrating a learned velocity field that governs how an initial noise sample evolves into a sequence of robot actions. In this paper, we introduce \textbf{Residual Velocity Steering (RVS)} to correct this generation process by adjusting the model-predicted velocity rather than directly modifying the generated actions. Specifically, for each demonstrated action chunk, we construct a straight path between the chunk and a fixed noise sample. At each solver time, we cache the difference between the path’s known velocity and the velocity predicted by the frozen model. At deployment, each retrieved velocity correction changes the intermediate action chunk at which the model makes its next prediction, under the same current observation. Additionally, we introduce \textbf{Res-Act}, a simple implementation that adds the retrieved correction after the frozen flow policy has decoded an action chunk. Both RVS and Res-Act use the same demonstration windows, retrieval weights, perform the same number of online model evaluations, and require only forward passes to build the bank.

We conduct extensive experiments across 4,320 paired episodes (8 methods $\times$ 6 tasks $\times$ 9 shifts $\times$ 10 initial states, i.e., 540 shifted rollouts per method) on unseen LIBERO-90 tasks. RVS reaches \textbf{52.4\%} mean OOD success, achieving the highest point estimate among weight-preserving methods overall and in both prior regimes. Stratifying tasks by base-policy priors reveals two clear empirical regimes: on \emph{In-Prior} tasks where pretrained visual priors apply, RVS (\textbf{69.3\%}) matches or slightly exceeds 50M-parameter LoRA (65.9\%) without gradient updates and leads overall under sensor degradation (60.0\% vs.\ 51.7\%); on \emph{Out-of-Prior} tasks under external camera rotations, viewpoint-sensitive prefix keys drift, defining the empirical boundary of weight-preserving retrieval. Our contributions are:
\begin{itemize}
  \item \textbf{Few-shot adaptation through residual retrieval.}
  We introduce Residual Velocity Steering (RVS), which uses demonstrations to correct a frozen flow policy during action decoding, and Res-Act, which applies a correction to the decoded action. The two methods share the same demonstration windows, retrieval weights, reference noise, and number of online model evaluations, allowing us to study where a correction should enter the policy.

  \item \textbf{When residual corrections transfer.}
  We derive a local condition under which the endpoint correction required by a frozen policy changes less than the expert action along a given scene perturbation. We also identify a straight-bridge velocity field for which RVS and Res-Act produce exactly the same action. For more general fields, we characterize how an early correction changes the intermediate action chunk and can alter subsequent velocity predictions under the current observation.

  \item \textbf{Evaluation under scene shifts.}
  We compare eight methods across nine distribution shifts on six LIBERO-90 tasks using 4,320 matched simulation rollouts. A visual-prefix intervention tests whether the decoder still uses the current scene when retrieval is held fixed. We also evaluate three-demonstration adaptation on a Franka FR3 under shifts in object and goal placement.
\end{itemize}

\begin{figure*}[t]
  \centering
  \includegraphics[width=.94\textwidth]{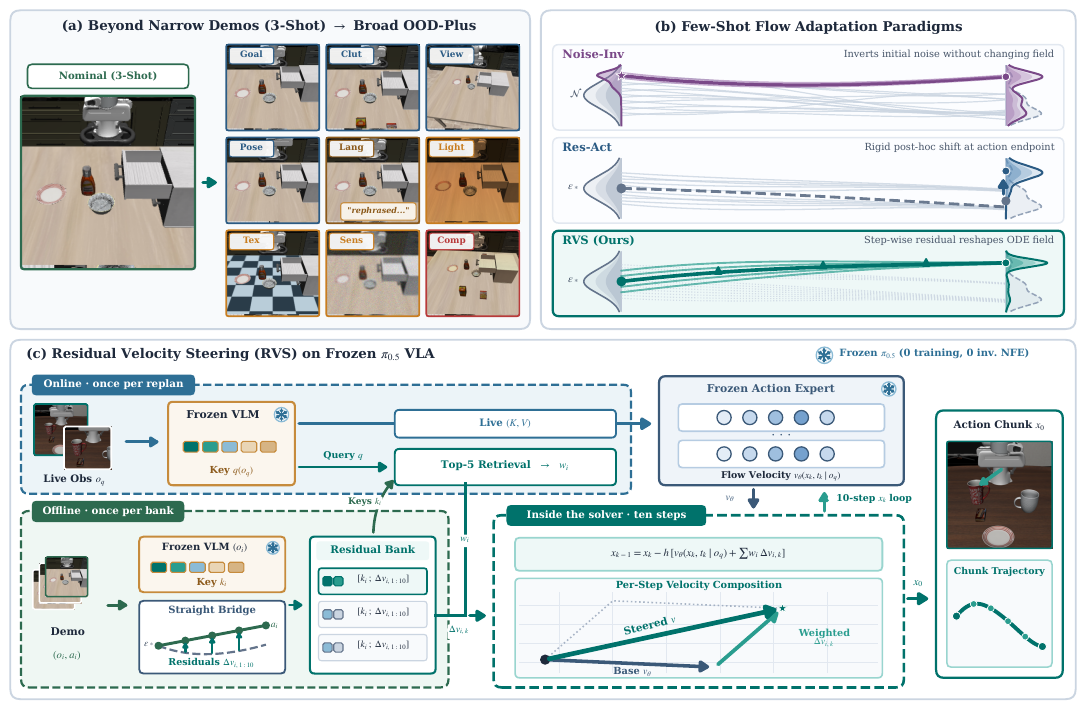}
  \caption{Adapting beyond narrow demonstrations. (a) Three narrow \emph{Nominal} demonstrations are evaluated zero-shot across all nine OOD-Plus shifts. (b) Comparison of weight-preserving flow adaptation paradigms: unlike initial-noise inversion (Noise-Inv) or rigid endpoint shifts (Res-Act), RVS reshapes the ODE velocity field at every step without inversion. (c) Residual Velocity Steering on frozen $\pi_{0.5}$: offline, each demonstration window supplies a retrieval key and ten velocity residuals evaluated along a known straight bridge; at each replan, the live observation selects five neighbors with shared weights $w_i$ and conditions the frozen action expert, while the solver composes step-dependent residuals $\Delta v_{i,k}$ over ten denoising steps to produce the action chunk $x_0$.}
  \label{fig:concept}
\end{figure*}

\section{Related Work}
\paragraph{VLA robustness and retrieval-augmented adaptation}
LIBERO \cite{libero} and LIBERO-Plus \cite{liberoplus} showed that generalist VLAs \cite{pi0,pi05} degrade sharply under viewpoint, robot-pose, layout, and compositional shifts. Non-parametric retrieval methods such as VINN \cite{vinn} and Retrieve-then-Steer \cite{retrieve} adapt policies without weight updates, while TraceFlow \cite{trace} guides frozen flow policies using rollout density estimates. However, absolute-action retrieval anchors to demonstration poses, and rollout-memory methods assume online trial-and-error. We freeze a static 3-shot demonstration bank collected in a narrow Nominal box and evaluate broad zero-shot transfer across all LIBERO-Plus axes.

\paragraph{Latent-noise and velocity-space steering}
Diffusion Policy \cite{chi}, Flow Matching \cite{lipman}, and Rectified Flow \cite{liu} enabled closed-loop generative action chunking. Steering frozen policies via initial noise includes latent RL (DSRL \cite{dsrl}), human-in-the-loop inversion (FlowDAgger \cite{flowdagger}), and rollout search (Golden Ticket \cite{golden}). Partial-denoising bridges (SDEdit \cite{sdedit}, Retrieve-then-Steer \cite{retrieve}) start from noised anchors, whereas FlowEdit \cite{flowedit} and CDS \cite{cds} steer intermediate trajectories without inversion via dual-prompt differentials or learned token offsets. Unlike CDS or FlowEdit, RVS computes analytical action-velocity residuals from forward passes of a single frozen VLA, enabling an NFE-matched comparison between solver-interior steering (RVS) and post-hoc endpoint correction (Res-Act).

\paragraph{Few-shot fine-tuning and residual control}
LoRA \cite{lora} updates low-rank weights efficiently, yet narrow few-shot fine-tuning erodes pretrained invariances and induces forgetting on prior tasks. Residual RL frameworks \cite{resip,rfs} train auxiliary residual networks via online environment interaction. In RVS, bank construction requires no additional environment interaction and zero gradient updates, preserving base weights with zero parameter-level forgetting.

\section{Residual Velocity Steering: Formulation and Analysis}
\label{sec:method}

We adapt a frozen flow VLA policy (specifically $\pi_{0.5}$~\cite{pi05}) from three demonstrations of a manipulation task. Given an observation $o \in \mathcal{O}$ consisting of two RGB camera views (third-person and wrist), robot proprioception, and a language instruction, the frozen action expert predicts a velocity $v_\theta(x,t\mid o)$ over normalized action chunks $\mathcal{X} = \mathbb{R}^{H_a \times d_a}$ ($H_a=10, d_a=32$ in LIBERO, with 7 active DoF and 25 zero-padded dimensions) at solver time $t \in (0, 1]$. We split each demonstration into overlapping $H_a$-action windows with stride 5, retaining the final window, so $\mathcal{D}=\{(o_i, a_i)\}_{i=1}^M$ pairs each observation $o_i$ with a normalized expert action chunk $a_i = a^*(o_i)$. We draw one reference noise sample $\epsilon_* \sim \mathcal{N}(0,I)$ and reuse it for bank construction and deployment. Both queries $o_q$ and demonstration windows $o_i$ are indexed by unit-normalized keys $q, k_i \in \mathbb{S}^{d-1}$ obtained by FP32 mean-pooling valid visual-language prefix tokens from layer 14 of the frozen VLM; at test time we retrieve the $K=5$ nearest keys $\mathcal{N}_K(q)$ by cosine similarity with softmax weights $w_i(o_q) = \exp(\langle q, k_i\rangle/\tau) / \sum_{j\in\mathcal{N}_K(q)} \exp(\langle q, k_j\rangle/\tau)$ ($\tau=0.02$).

\subsection{What Can Transfer from a Demonstration?}

Consider a policy that reaches toward the correct object but closes its gripper too early. If the object moves to the right, the policy may already adjust its reach to the new position. A demonstration from the original scene can still provide a useful correction to the grasp timing, even though replaying the demonstrated reach would place the gripper at the wrong location.

To express this idea, let $x_k^{\mathrm{base}}(o)$ denote the unsteered Euler trajectory starting from $x_N^{\mathrm{base}}(o)=\epsilon_*$ ($N=10, h=1/N=0.1, t_k=kh$), and let $F_{\epsilon_*}(o) := x_0^{\mathrm{base}}(o)$ be the action chunk decoded by the frozen policy at observation $o$. For a demonstration window $(o_i, a_i)$, we store the endpoint correction $c_i := a_i - F_{\epsilon_*}(o_i)$. At a new observation $o_q$, \textbf{Res-Act} retrieves nearby demonstration windows and adds their weighted corrections to the action generated for the current scene:
\begin{equation}
  \widehat{a}_{\mathrm{end}}(o_q)
  = F_{\epsilon_*}(o_q) + \lambda \sum_{i\in\mathcal{N}_K(q)} w_i(o_q)\,c_i, \qquad (\lambda=1).
  \label{eq:end}
\end{equation}
Here the weights satisfy $w_i(o_q)\ge 0$ and $\sum_{i\in\mathcal{N}_K(q)} w_i(o_q)=1$.

This construction gives a simple transfer criterion. Let $c(o_q)=a^*(o_q)-F_{\epsilon_*}(o_q)$ denote the correction that the query would require. By Eq.~\eqref{eq:end} at $\lambda=1$, $\widehat{a}_{\mathrm{end}}(o_q)-a^*(o_q) = \sum_i w_i(o_q)c_i - c(o_q)$. The demonstration and query can therefore require different expert actions and still share a useful correction, for example when the expert and frozen policy adjust their reaches similarly as the object moves. Proposition~\ref{prop:transfer} formalizes this decomposition and local transfer criterion (proof in Appendix~\ref{app:proofs}).

\begin{proposition}[Local Residual Transfer and Directional Covariance]
\label{prop:transfer}
Let $c(o):=a^*(o)-F_{\epsilon_*}(o)$, let $o_{\mathrm{ref}}\in\mathcal{U}\subset\mathcal{O}$ be an unperturbed phase-aligned nominal reference (not necessarily in $\mathcal{D}$), and assume $a^*$ and $c$ are uniformly locally Lipschitz on $\mathcal{U}$ with constants $L_a$ and $L_c$ under metric $d(\cdot,\cdot)$. For any retrieval weights satisfying $w_i(o_q)\ge 0$, $\sum_{i\in\mathcal{N}_K(q)} w_i(o_q)=1$, and $\lambda=1$:

\emph{(1) Two-term error decomposition.} For any query $o_q\in\mathcal{O}$ (continuous or discrete shift),
\begin{align}
  \|\widehat{a}_{\mathrm{end}}(o_q) - a^*(o_q)\| &\le \mathcal{E}_{\mathrm{Jac}}(o_q, o_{\mathrm{ref}}) + \mathcal{E}_{\mathrm{key}}(o_q, o_{\mathrm{ref}}), \label{eq:bound}\\
  \mathcal{E}_{\mathrm{Jac}}(o_q, o_{\mathrm{ref}}) &:= \|c(o_q) - c(o_{\mathrm{ref}})\|, \nonumber\\
  \mathcal{E}_{\mathrm{key}}(o_q, o_{\mathrm{ref}}) &:= \Big\|\sum_{i\in\mathcal{N}_K(q)} w_i(o_q)\,c_i - c(o_{\mathrm{ref}})\Big\|. \nonumber
\end{align}
At $o_q = o_{\mathrm{ref}}$, $\mathcal{E}_{\mathrm{Jac}}=0$; whenever $\mathcal{N}_K(q)\subset\mathcal{U}$ with support radius $R_{\mathrm{supp}}(q):=\sum_i w_i(o_q)d(o_i,o_{\mathrm{ref}})$, $\mathcal{E}_{\mathrm{key}}\le L_c R_{\mathrm{supp}}(q)$.

\emph{(2) Directional covariance under continuous shifts.} Under a smooth shift $o_q=\mathcal{T}_\delta(o_{\mathrm{ref}})$ ($\mathcal{T}_0(o_{\mathrm{ref}})=o_{\mathrm{ref}}$) with locally Lipschitz derivatives $\nabla_\delta a^*(o_{\mathrm{ref}})$ and $\nabla_\delta F_{\epsilon_*}(o_{\mathrm{ref}})$ and $\mathcal{N}_K(q)\subset\mathcal{U}$, absolute-action retrieval (\textbf{VINN}) obeys $\|\widehat{a}_{\mathrm{VINN}}(o_q)-a^*(o_q)\|\ge \|\nabla_\delta a^*(o_{\mathrm{ref}})\delta\| - L_a R_{\mathrm{supp}}(q) - \mathcal{O}(\|\delta\|^2)$, whereas $\mathcal{E}_{\mathrm{Jac}}$ has strictly smaller first-order sensitivity along unit direction $\hat{\delta}=\delta/\|\delta\|$ than $\|\nabla_\delta a^*(o_{\mathrm{ref}})\hat{\delta}\|$ if and only if
\begin{equation}
  \big\langle \nabla_\delta F_{\epsilon_*}(o_{\mathrm{ref}})\hat{\delta},\; \nabla_\delta a^*(o_{\mathrm{ref}})\hat{\delta} \big\rangle > \frac{1}{2}\big\|\nabla_\delta F_{\epsilon_*}(o_{\mathrm{ref}})\hat{\delta}\big\|^2.
  \label{eq:covariant_cond}
\end{equation}
\end{proposition}

Proposition~\ref{prop:transfer} clarifies both when residual transfer succeeds and where it fails: whenever Eq.~\eqref{eq:covariant_cond} holds, the required correction has smaller first-order variation along this perturbation direction than the expert action itself, whereas severe camera rotation inflates retrieval mismatch $\mathcal{E}_{\mathrm{key}}$ and missing base priors inflate $\mathcal{E}_{\mathrm{Jac}}$. The remaining question is whether applying the correction earlier, while the policy is still decoding its action, changes the result.

\subsection{Turning an Action Demonstration into Velocity Corrections}

A demonstration gives us the action chunk that the policy should produce; it does not provide intermediate states of the model's denoising process. We construct those states by connecting the demonstrated chunk $a_i$ to the reference noise $\epsilon_*$ with a straight line in normalized action-chunk space:
\[
  b_i(t) = (1-t)a_i + t\epsilon_*.
\]
Here $t$ is solver time. The robot's physical motion is represented within the action chunk, whereas $b_i(t)$ describes how that entire chunk evolves during decoding.

The tangent of this reference path is known analytically at every solver time: $u_i = \epsilon_* - a_i$. We can therefore ask a concrete question at each grid point $t_k = kh$ ($k=1,\ldots,N$): given the demonstration observation $o_i$, how much would the frozen model's predicted velocity have to change to follow this path? We store that difference as the velocity residual:
\begin{equation}
  \Delta v_{i,k}
  = u_i-v_\theta\!\left(b_i(t_k),t_k\mid o_i\right),
  \qquad k=1,\ldots,N.
  \label{eq:rvs_bank}
\end{equation}
Starting from $x_N^{\mathrm{RVS}}=\epsilon_*$, \textbf{Residual Velocity Steering (RVS)} combines the live model prediction with the retrieved velocity correction at each Euler step ($k=N,\ldots,1$):
\begin{equation}
  \begin{aligned}
    \overline{\Delta v}_{q,k}
      &= \sum_{i\in\mathcal{N}_K(q)} w_i(o_q)\,\Delta v_{i,k}, \\
    x_{k-1}^{\mathrm{RVS}}
      &= x_k^{\mathrm{RVS}}-h\left[
           v_\theta\!\left(x_k^{\mathrm{RVS}},t_k\mid o_q\right)+\lambda\,\overline{\Delta v}_{q,k}
         \right],
  \end{aligned}
  \label{eq:rvs_step}
\end{equation}
with $\lambda=1$.

At each replan, the robot acquires the current observation and retrieves five demonstration windows. The observation, neighbors, and retrieval weights stay fixed throughout the ten denoising steps for that action chunk. What changes from one step to the next is the intermediate chunk at which the model predicts a velocity. A correction applied early can therefore affect later predictions, even though they are all conditioned on the same camera images.

A useful check is the single-demonstration case. If the query equals a stored observation, that window receives unit weight, and the steering strength is $\lambda=1$, then the model velocity plus the stored residual equals the reference-path tangent $u_i$ at every step. Starting from the shared noise sample $\epsilon_*$, the solver follows the reference line and recovers the demonstrated action chunk $a_i$ exactly. All reference points $b_i(t_k)$ are available during bank construction, so computing the corrections requires only forward passes and no ODE inversion. Algorithm~\ref{alg:rvs} summarizes offline bank construction and online execution.

\begin{algorithm}[!t]
\caption{Residual Velocity Steering (RVS)}
\label{alg:rvs}
\scriptsize
\begin{algorithmic}[1]
\Require Frozen flow VLA $(\phi_{\mathrm{L14}}, v_\theta)$, few-shot windows $\mathcal{D}=\{(o_i, a_i)\}_{i=1}^M$, fixed noise $\epsilon_*\sim\mathcal{N}(0,I)$, steps $N=10$ ($h=1/N$), $K=5$, $\tau=0.02$.
\State \textbf{Offline Forward Bank Construction (0 inversion NFE):}
\For{each window $(o_i, a_i) \in \mathcal{D}$}
  \State $k_i \gets \phi_{\mathrm{L14}}(o_i) / \|\phi_{\mathrm{L14}}(o_i)\|_2$;\quad $u_i \gets \epsilon_* - a_i$
  \For{$k = 1, \dots, N$ \textbf{in parallel}}
    \State $t_k \gets k h$;\quad $b_i(t_k) \gets (1 - t_k)a_i + t_k\epsilon_*$
    \State $\Delta v_{i,k} \gets u_i - v_\theta(b_i(t_k), t_k \mid o_i)$
  \EndFor
\EndFor
\State \textbf{Online Replanning on Live Observation $o_q$:}
\State $q \gets \phi_{\mathrm{L14}}(o_q) / \|\phi_{\mathrm{L14}}(o_q)\|_2$;\quad retrieve top-$K$ neighbors $\mathcal{N}_K(q)$
\State $w_i \gets \mathrm{softmax}_{i\in\mathcal{N}_K(q)}(\langle q, k_i\rangle / \tau)$;\quad $x_N \gets \epsilon_*$
\For{$k = N, \dots, 1$}
  \State $\overline{\Delta v}_{q,k} \gets \sum_{i\in\mathcal{N}_K(q)} w_i\,\Delta v_{i,k}$
  \State $x_{k-1} \gets x_k - h\,[v_\theta(x_k, t_k \mid o_q) + \overline{\Delta v}_{q,k}]$
\EndFor
\State Convert $x_0$ from normalized action coordinates to robot action units.
\State Execute the first five actions and acquire a new observation.
\end{algorithmic}
\end{algorithm}

\subsection{When Does Steering During Decoding Change the Action?}

RVS and Res-Act use the same demonstration windows, retrieval weights, reference noise, and $N=10$ online model evaluations per replan. Their difference is easiest to see by considering what the frozen policy evaluates after a correction. Res-Act completes the original denoising trajectory before adding its correction. RVS changes an intermediate action chunk, so the next velocity prediction is evaluated at a different point in action-chunk space.

There is an instructive case in which this distinction disappears. For the straight-bridge field $v_\theta(x,t\mid o)=(x-A(o))/t$, applying the retrieved corrections during decoding gives exactly the same final action as adding the endpoint correction after decoding. For a general field, the final actions can differ, depending both on how the field varies along the corrected query trajectory and on how the demonstration reference paths differ from the policy's own decoding trajectories (proof in Appendix~\ref{app:proofs}).

\begin{proposition}[Affine-Bridge Equivalence and Path-Coupled Difference]
\label{prop:rvs}
Let $h=1/N$, $t_k=kh$ ($k=N,\ldots,1$), $x_N^{\mathrm{RVS}}=x_N^{\mathrm{base}}=\epsilon_*$, $\sum_{i\in\mathcal{N}_K(q)} w_i = 1$, and $\lambda\in\mathbb{R}$.

\emph{(1) Exact affine-bridge equivalence.} If $v_\theta(x,t\mid o)=(x-A(o))/t$ for all $t\in(0,1]$, then for every $N\ge 1$, $\{w_i\}$, and $\lambda$, RVS and Res-Act are algebraically identical: $x_0^{\mathrm{RVS}}(o_q) \equiv \widehat{a}_{\mathrm{end}}(o_q)$.

\emph{(2) Path-coupled difference on general $C^1$ fields.} For any $v_\theta$ continuously differentiable in $x$, let $\delta x_k := x_k^{\mathrm{RVS}}(o_q) - x_k^{\mathrm{base}}(o_q)$, $\delta b_{i,k} := b_i(t_k) - x_{i,k}^{\mathrm{base}}(o_i)$, and define segment-averaged Jacobians $J_{q,k}:=\int_0^1 \nabla_x v_\theta(x_k^{\mathrm{base}}(o_q)+s\delta x_k, t_k\mid o_q)\,ds$ and $J_{i,k}:=\int_0^1 \nabla_x v_\theta(x_{i,k}^{\mathrm{base}}(o_i)+s\delta b_{i,k}, t_k\mid o_i)\,ds$. Then
\begin{align}
  x_0^{\mathrm{RVS}}(o_q) - \widehat{a}_{\mathrm{end}}(o_q)
  &= -h \sum_{k=1}^N \Big( J_{q,k}\,\delta x_k \nonumber\\
  &\quad - \lambda \sum_{i\in\mathcal{N}_K(q)} w_i\,J_{i,k}\,\delta b_{i,k} \Big).
  \label{eq:path_diff}
\end{align}
\end{proposition}

A two-step example illustrates why the intervention site can matter. Let an object displacement $p$ change the desired action from $1$ to $1+p$. In the example derived in Appendix~\ref{app:proofs}, the uncorrected decoder remains at an intermediate state of zero, where its second velocity prediction is insensitive to $p$. Res-Act adds the stored endpoint correction and produces $1$. RVS moves the intermediate state to $1/2$ on the first step; at that state, the second velocity prediction responds to the displacement, giving a final action of $1+p$. Reversing the sign of that response would instead give $1-p$. Whether intermediate steering helps therefore depends on the response of the frozen model along the corrected path, which we evaluate empirically in Section~\ref{sec:results}. Appendix~\ref{app:proofs} also provides a curvature-remainder remark comparing RVS with latent-noise inversion (\textbf{Noise-Inv}).

\section{Experiments}
\label{sec:results}
\begin{table*}[!t]
\centering
\caption{Three-shot closed-loop success (\%). Mean OOD averages the nine shifted conditions. Bold success rates mark the best frozen methods.}
\label{tab:main}
\scriptsize
\setlength{\tabcolsep}{3.8pt}
\begin{tabular}{@{}lcccrrrrrrrrrrrr@{}}
\toprule
& & & & \multicolumn{9}{c}{\textbf{OOD-Plus (9 Axes)}} & \multicolumn{3}{c}{\textbf{Summary}} \\
\cmidrule(lr){5-13}\cmidrule(lr){14-16}
Method (3-shot) & Inv. & Wt. & Nom. & Goal & Clut & View & Pose & Lang & Light & Tex & Sens & Comp & In-Pr. & Out-Pr. & Mean OOD \\
\midrule
\rowcolor{refbg}
\textit{LoRA-Dual (Ref.)} & \textit{N} & \textit{Y} & \textit{76.7} & \textit{61.7} & \textit{76.7} & \textit{48.3} & \textit{45.0} & \textit{80.0} & \textit{81.7} & \textit{68.3} & \textit{51.7} & \textit{33.3} & \textit{65.9} & \textit{55.6} & \textit{60.7} \\
\midrule
Base-Flow & N & N & 33.3 & 33.3 & 26.7 & \runnerup{26.7} & 21.7 & 28.3 & 25.0 & 25.0 & 18.3 & 13.3 & 46.7 & 1.9 & 24.3 \\
Fixed-Noise & N & N & 30.0 & 33.3 & 35.0 & 20.0 & 23.3 & 13.3 & 28.3 & 21.7 & 18.3 & 15.0 & 46.3 & 0.0 & 23.1 \\
VINN & N & N & 63.3 & 30.0 & 55.0 & 6.7 & 13.3 & 60.0 & 58.3 & 35.0 & 43.3 & 0.0 & 40.4 & 26.7 & 33.5 \\
Abs-Vel & N & N & 56.7 & 33.3 & 63.3 & 11.7 & 20.0 & 66.7 & 55.0 & 31.7 & 45.0 & 0.0 & 44.8 & 27.8 & 36.3 \\
Noise-Inv & Y & N & 65.0 & 50.0 & 65.0 & \best{30.0} & \best{48.3} & 55.0 & 58.3 & 46.7 & 45.0 & \runnerup{16.7} & 65.9 & 26.3 & 46.1 \\
Res-Act (Ours) & N & N & \best{75.0} & \runnerup{61.7} & \best{66.7} & 13.3 & \runnerup{45.0} & \best{70.0} & \runnerup{65.0} & \runnerup{51.7} & \runnerup{48.3} & \best{21.7} & \runnerup{67.4} & \runnerup{31.1} & \runnerup{49.3} \\
\rowcolor{oursbg}
\textbf{RVS (Ours)} & \textbf{N} & \textbf{N} & \best{75.0} & \best{63.3} & \runnerup{65.0} & 25.0 & 43.3 & \runnerup{68.3} & \best{70.0} & \best{60.0} & \best{60.0} & \runnerup{16.7} & \best{69.3} & \best{35.6} & \best{52.4} \\
\bottomrule
\end{tabular}
\end{table*}

\subsection{Narrow-to-Broad Evaluation Protocol}

We evaluate the frozen open-source $\pi_{0.5}$-LIBERO checkpoint on six unseen LIBERO-90 tasks. For each task, we adapt from three clean demonstrations collected near one edge of the nominal workspace. We evaluate on nominal resets and nine calibrated LIBERO-Plus-style shifts~\cite{liberoplus}: goal displacement (\emph{Goal}), distractor clutter (\emph{Clut}), camera viewpoint (\emph{View}), initial robot pose (\emph{Pose}), instruction paraphrase (\emph{Lang}), lighting (\emph{Light}), background texture (\emph{Tex}), sensor degradation (\emph{Sens}), and a multi-factor composite shift (\emph{Comp}); exact perturbation parameters are detailed in Appendix~\ref{app:protocol}. All adaptation data come strictly from the nominal setting. We retain the task grouping established in the earlier 30-state nominal spatial evaluation, where native success was 52.2\% for the three \emph{In-Prior} tasks (\texttt{029}, \texttt{060}, \texttt{079}) and 0.0\% for the three \emph{Out-of-Prior} tasks (\texttt{008}, \texttt{058}, \texttt{071}). On the ten-state nominal resets used in the present benchmark, Base-Flow succeeded in 20/30 (66.7\%) and 0/30 (0.0\%) trials in these groups, respectively; across the nine shifted conditions, its corresponding success rates were 46.7\% and 1.9\%.

VINN and Res-Act apply retrieved information at the decoded endpoint, while Abs-Vel (similarity-weighted absolute velocity attraction) and RVS intervene inside the ODE solver. All four share identical demonstration windows and layer-14 retrieval keys. We additionally evaluate native (\textbf{Base-Flow}) and fixed-noise (\textbf{Fixed-Noise}) decoding, offline fixed-point latent inversion (\textbf{Noise-Inv}, $10\times 5$ Per-step FP), and 50M-parameter dual-tower LoRA (\textbf{LoRA-Dual}, 300 updates on the identical 3 demonstrations; full baseline hyperparameters in Appendix~\ref{app:protocol}). Each method uses the same ten official initial states per task and condition (verified by settled-state SHA-256 and per-step noise hashes), with a 400-step horizon, yielding 4,320 shifted rollouts (8 methods $\times$ 6 tasks $\times$ 9 shifts $\times$ 10 initial states; 540 shifted rollouts per method). We report mean success across shifts and estimate 95\% confidence intervals (CIs) for paired differences via within-task bootstrap resampling (10,000 draws).

\subsection{Three-Shot Transfer Across Nine Shifts}

Retrieving a correction relative to the frozen policy improved mean success at both intervention sites (Table~\ref{tab:main}). At the action endpoint, Res-Act reached 49.3\%, compared with 33.5\% for absolute-action retrieval (VINN). During decoding, RVS reached \textbf{52.4\%}, compared with 36.3\% for Abs-Vel, attaining the highest point estimate among the frozen methods tested---significantly outperforming Base-Flow ($+28.15$\,pp $[+23.15,+32.96]$), VINN ($+18.89$\,pp $[+12.96,+25.00]$), Abs-Vel ($+16.11$\,pp $[+10.19,+22.22]$), and Noise-Inv ($+6.30$\,pp $[+2.22,+10.19]$). The difference within the residual pair was smaller: RVS exceeded Res-Act by 3.15 percentage points on average, with a paired 95\% confidence interval of $[-0.56,+6.67]$ (largest per-axis gains on \emph{View} and \emph{Sens}, each $+11.7$\,pp). Thus, the clearest pattern across these comparisons is the benefit of retrieving a model-relative correction; the aggregate comparison leaves uncertainty about the additional gain from applying that correction during decoding.

\begin{figure}[!t]
  \centering
  \includegraphics[width=\columnwidth]{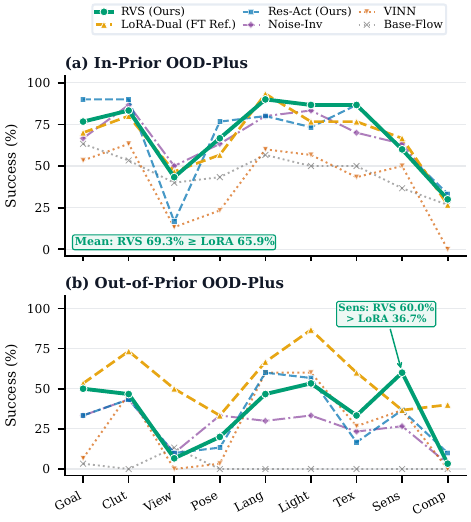}
  \caption{Success under nine shifts, grouped by nominal base-policy success. Each panel contains three tasks.}
  \label{fig:main}
\end{figure}

LoRA-Dual achieves the highest overall mean success (60.7\%), yet Figure~\ref{fig:main} reveals a sharp two-regime split by nominal base prior. On \emph{In-Prior} tasks, RVS (\textbf{69.3\%}) and LoRA-Dual (65.9\%, difference $+3.33$\,pp $[-1.85,+8.52]$) perform comparably without weight updates, while RVS leads overall under sensor degradation (60.0\% vs.\ 51.7\%). On \emph{Out-of-Prior} tasks (1.9\% shifted OOD for Base-Flow), RVS reaches \textbf{35.6\%}---first among all frozen methods ($+9.26$\,pp $[+2.22,+15.94]$ over Noise-Inv at 26.3\%)---but trails LoRA-Dual by 20.0\,pp (95\% CI $[11.9,27.8]$), concentrated under \emph{View} (6.7\% vs.\ 50.0\%) and \emph{Comp} (3.3\% vs.\ 40.0\%) where external camera rotation and missing base priors coincide.

\subsection{Visual Conditioning, Support Scaling, and Seed Robustness}

\begin{figure}[!t]
  \centering
  \includegraphics[width=\columnwidth]{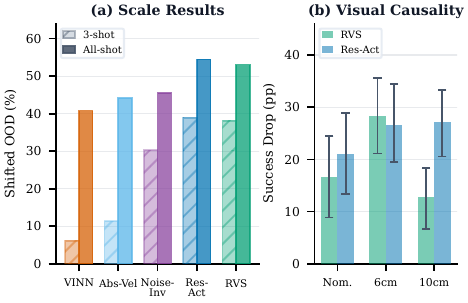}
  \caption{Residual adaptation under object displacement. (a) Shifted-task success with three demonstrations or the full demonstration bank. (b) Success drop when the decoder's current visual prefix is replaced by the closest demonstration prefix while retrieval is held fixed. Positive values indicate that replacement reduced success. Error bars show paired 95\% confidence intervals.}
  \label{fig:pose}
\end{figure}

In a separate spatial evaluation (30 paired states/task/shift), we displace target objects by 6 or 10\,cm. At each replan, the current observation still determines the retrieved windows and weights. The \textbf{Matched-KV} intervention replaces the decoder's dual-camera prefix with the top-1 demonstration window's prefix while holding retrieval keys, weights, proprioception, and residuals fixed. Pooled across the 6\,cm and 10\,cm displacement conditions, success drops by 20.6\,pp $[15.6,25.6]$ for RVS and 26.9\,pp $[21.7,32.2]$ for Res-Act (Fig.~\ref{fig:pose}b also displays the nominal reset condition separately). The negative interaction ($-6.39$\,pp $[-12.22,-0.28]$) reflects a smaller drop for RVS than for Res-Act under this intervention, while both $>20$\,pp drops confirm that live visual features continue to contribute to decoding when retrieval is held fixed.

Expanding the bank to all training trajectories improves all five retrieval methods on these displacements (Fig.~\ref{fig:pose}a): Res-Act reaches \textbf{54.4\%} (using 45.3\% of RVS's cache size: 58.0 vs.\ 128.2\,MB) and RVS reaches \textbf{53.1\%}, both outperforming Noise-Inv (45.6\%), Abs-Vel (44.2\%), and VINN (40.8\%) with zero inversion. Thus, Res-Act offers a lighter alternative when demonstration support is dense. Under sparse 3-shot support, rebuilding residual banks across $n=5$ independent reference Gaussians (900 OOD episodes/method) yielded mean shifted success of 36.8\% for RVS vs.\ 31.0\% for Res-Act (Fixed-Noise 15.8\%; RVS exceeded Res-Act on all 5/5 seeds and beat Noise-Inv by $+6.22$\,pp $[+0.67,+12.00]$ vs.\ $+0.44$\,pp $[-5.89,+7.00]$ for Res-Act). Across five bank reconstructions, the observed sample standard deviation was 1.4 percentage points for RVS and 5.1 for Res-Act. The paired variance-difference test gave $p=0.144$. Finally, across demonstration trajectories paired by relative progress, the empirical ratio of median residual and action slopes over executed $5\times 7$ actions at layer-14 cosine distances in $[0.01,0.02)$ was below one for all six tasks ($0.760$--$0.959$), consistent with smaller local variation in the required endpoint correction at this scale.

\subsection{Adaptation Cost and Prior-Skill Retention}

Preparing all six three-shot banks serially on an exclusive H100 takes 127.3\,s for RVS (4,830 forward NFE, 0 inversion NFE, 10.5\,MB cache), compared with 109.2\,s for Res-Act (4.9\,MB), 244.8\,s for serial cold latent inversion in Noise-Inv (33,810 NFE, $7.0\times$ more NFE), and 3,169.5\,s summed training wall-clock for LoRA-Dual ($25\times$ GPU-seconds, 599.9\,MB adapters; Table~\ref{tab:cost}). Online, RVS and Base-Flow both execute ten model evaluations per replan. On the same compact-prefix backend, RVS increased median replanning latency by 0.6\,ms (95.3 vs.\ 94.7\,ms) and 95th-percentile latency by 18.8\,ms (115.8 vs.\ 97.0\,ms); under full prefixes, median latency was 131.5 vs.\ 146.1\,ms for LoRA-Dual.

\begin{table}[!t]
\centering
\caption{Six-task preparation and per-replan latency on one H100. $^*$LoRA timings use full prefixes.}
\label{tab:cost}
\scriptsize
\setlength{\tabcolsep}{3.4pt}
\begin{tabular}{@{}lrrrr@{}}
\toprule
Method (3-shot) & Prep (s) & Off.\ NFE (Inv.) & On.\ NFE & P50 / P95 (ms) \\
\midrule
\rowcolor{refbg}
\textit{LoRA-Dual (Ref.)} & \textit{3,169.5} & \textit{--- (300 upd.)} & \textit{10} & \textit{146.1 / 148.8$^*$} \\
\midrule
Base-Flow & 0.0 & 0 (0) & 10 & 94.7 / 97.0 \\
VINN & --- & 0 (0) & 0 & 54.1 / 75.7 \\
Abs-Vel & --- & 0 (0) & 10 & 124.1 / 129.6 \\
Noise-Inv & 244.8 & 33,810 (24,150) & 10 & 98.3 / 107.7 \\
Res-Act (Ours) & 109.2 & 4,830 (0) & 10 & 95.8 / 119.5 \\
\rowcolor{oursbg}
\textbf{RVS (Ours)} & \textbf{127.3} & \textbf{4,830 (0)} & \textbf{10} & \textbf{95.3 / 115.8} \\
\bottomrule
\end{tabular}
\end{table}

With the task-specific bank disabled, execution returned to the frozen base policy, which succeeded in 79/80 prior-skill trials across eight LIBERO-4 tasks (Table~\ref{tab:retention}). The LoRA comparisons were evaluated with their adapters active: adapting on In-Prior task \texttt{029} retained 80/80 for LoRA-Dual but dropped Action-Expert LoRA (\textbf{LoRA-AE}) to 60/80 ($+23.8$\,pp drop), whereas adapting on Out-of-Prior task \texttt{071} degraded retention to 53/80 (66.2\%, $+32.5$\,pp) for LoRA-Dual and 27/80 (33.8\%, $+65.0$\,pp) for LoRA-AE. Milder schedules on \texttt{071} ($0.3\times$ learning rate or 100 updates) still lost 23.8--43.8\,pp retention while achieving 10--15\% success on target spatial shifts.

\begin{table}[!t]
\centering
\caption{Prior-skill success on eight LIBERO-4 tasks and paired drop from the frozen base (pp).}
\label{tab:retention}
\scriptsize
\setlength{\tabcolsep}{4.0pt}
\begin{tabular}{@{}lrrr@{}}
\toprule
Model & Succ./Ep. & Ret.\ (\%) & Drop vs.\ Base [95\% CI] \\
\midrule
\rowcolor{oursbg}
\textbf{Frozen (RVS / Res-Act)} & \textbf{79/80} & \textbf{98.8} & \textbf{---} \\
LoRA-Dual (\texttt{029}) & 80/80 & 100.0 & $-1.2$ $[-3.8, +0.0]$ \\
LoRA-AE (\texttt{029}) & 60/80 & 75.0 & $+23.8$ $[+17.5, +30.0]$ \\
LoRA-Dual (\texttt{071}) & 53/80 & 66.2 & $+32.5$ $[+26.2, +38.8]$ \\
LoRA-AE (\texttt{071}) & 27/80 & 33.8 & $+65.0$ $[+61.2, +70.0]$ \\
\bottomrule
\end{tabular}
\end{table}

\subsection{Real-Robot Evaluation}

\begin{figure}[!ht]
    \centering
    \includegraphics[width=\columnwidth]{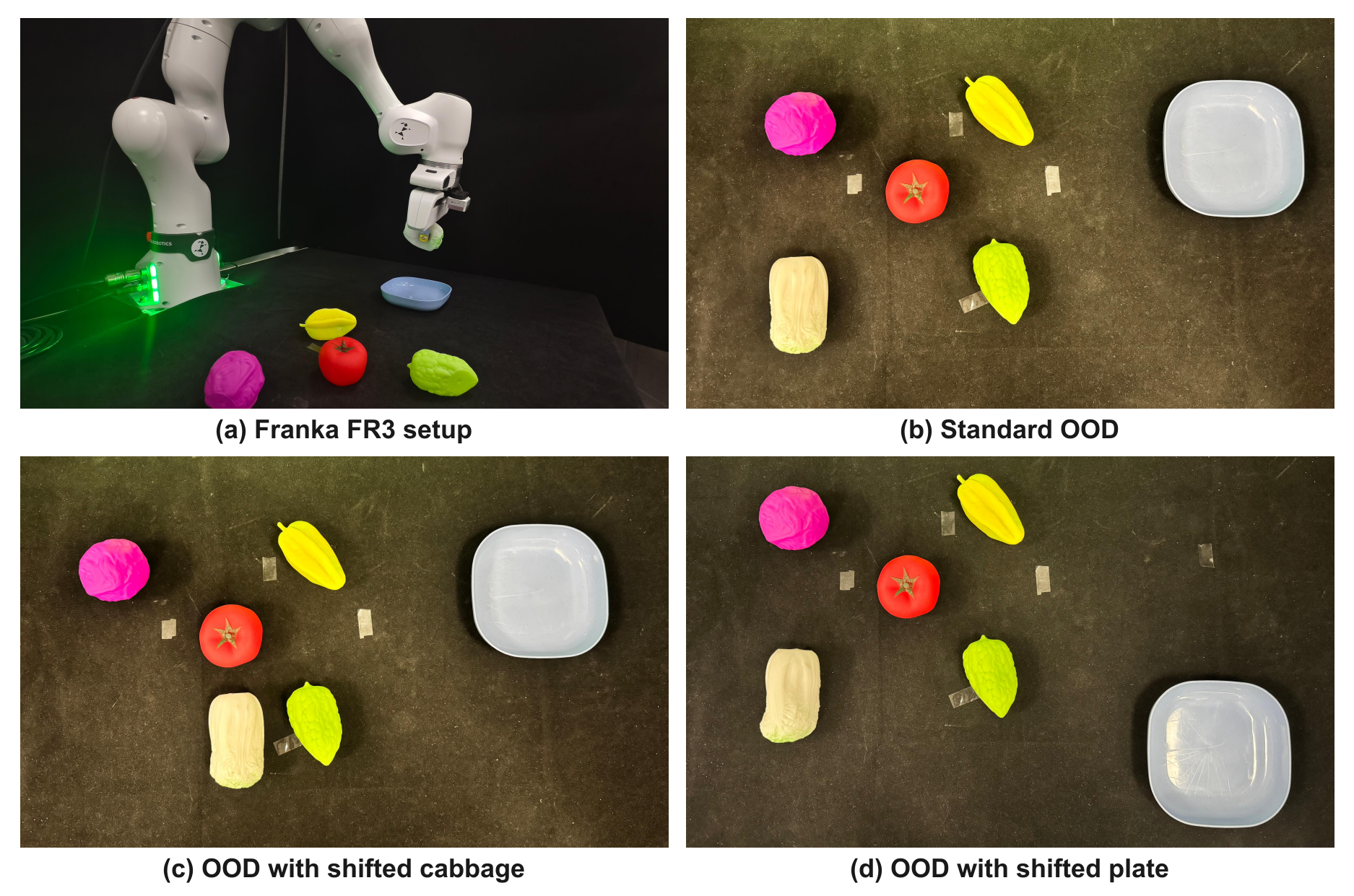}
    \caption{Franka FR3 experimental setup and placement conditions.
    (a) Robot setup. (b) Adaptation placement (labeled \emph{Standard OOD}). (c) Object shifted ($\approx 10$\,cm cabbage displacement).
    (d) Goal shifted ($\approx 10$\,cm plate displacement).}
    \label{fig:fr3_scenes}
\end{figure}

The FR3 evaluation tests few-shot adaptation of an existing pick-and-place policy on a 7-DoF Franka Research 3 robot equipped with a parallel gripper, a wrist-mounted Intel RealSense D405 camera, and a third-person Intel RealSense D435 camera (Fig.~\ref{fig:fr3_scenes}a), controlled via the default $\pi_{0.5}$-DROID 15\,Hz joint-velocity receding-horizon interface. The base checkpoint (12k-step full fine-tune of $\pi_{0.5}$-DROID) had previously been trained on 150 tabletop demonstrations (50 each for picking red, green, and white objects onto a plate) collected with target objects near the center of the workspace. We froze this checkpoint and collected three additional demonstrations for the instruction ``\emph{pick the white object and put it in the plate}'' (succeeding when the white cabbage is grasped and stably placed inside the plate) with the target object in the bottom-left region (Fig.~\ref{fig:fr3_scenes}b). These three demonstrations were used only to build the RVS velocity residual bank with the same retrieval and steering hyperparameters as simulation (layer-14 keys, $K=5$, $\tau=0.02$, 10 Euler steps).

We evaluated the original policy and RVS across ten trials per condition under matched placement regions: at the adaptation placement (Fig.~\ref{fig:fr3_scenes}b), after shifting the target object by approximately 10\,cm (Fig.~\ref{fig:fr3_scenes}c), and after shifting the goal plate by approximately 10\,cm (Fig.~\ref{fig:fr3_scenes}d). As summarized in Table~\ref{tab:real}, the original policy succeeded in 5, 3, and 1 trials, respectively, whereas RVS succeeded in 8, 8, and 6 trials, for a total of 22/30 versus 9/30. These results provide a hardware test of three-demonstration adaptation for one task-trained policy under object and goal displacement.

\begin{table}[!ht]
\centering
\caption{Real-robot FR3 evaluation (10 trials per placement condition).}
\label{tab:real}
\scriptsize
\setlength{\tabcolsep}{4.0pt}
\begin{tabular}{@{} lccc @{}}
\toprule
Method (3 demos) & Adaptation placement & Object shifted & Goal shifted \\
\midrule
Base-Flow & 5/10 & 3/10 & 1/10 \\
\rowcolor{oursbg}
\textbf{RVS (Ours)} & \textbf{8/10} & \textbf{8/10} & \textbf{6/10} \\
\bottomrule
\end{tabular}
\end{table}

\section{Limitations, Future Work, and Conclusion}
\paragraph{Failure boundaries}
Table~\ref{tab:main} highlights two empirical failure boundaries of frozen retrieval: (1) under external camera rotations (\emph{View}), frozen retrieval drops below LoRA-Dual (25.0\% vs.\ 48.3\%); and (2) on \emph{Out-of-Prior} tasks where Base-Flow scores 0.0\% nominally and 1.9\% across shifts, RVS lifts shifted success to 35.6\% (leading all frozen methods, including Noise-Inv at 26.3\%) but trails gradient updates (55.6\%). These observed failures are consistent with retrieval mismatch ($\mathcal{E}_{\mathrm{key}}$) and changes in the base policy's visual response ($\mathcal{E}_{\mathrm{Jac}}$), though disentangling their individual closed-loop contributions remains open.

\paragraph{Future work}
Future directions include: (1) conducting more challenging FR3 real-robot OOD-Plus evaluations; (2) mitigating retrieval mismatch ($\mathcal{E}_{\mathrm{key}}$) via multi-view or object-centric viewpoint-equivariant retrieval keys; (3) expanding the OOD-Plus benchmark from 10 to all 20 official states per task (8,640 episodes); and (4) validating RVS on additional flow VLA and WAM backbones.

\paragraph{Conclusion}
A demonstration can remain useful after the action it records has become inappropriate for the current scene. Across six LIBERO-90 tasks, retrieving corrections relative to the frozen policy improved mean success at both the action endpoint and inside the flow solver. Replacing the decoder's current visual features with demonstration features reduced success for both residual methods, showing that the decoder continued to use the current scene when retrieval was held fixed. RVS achieved the highest mean success among the frozen methods tested. Endpoint correction remained competitive and used a smaller bank in the full-support spatial evaluation. The largest gap to LoRA-Dual occurred on tasks where the base policy already struggled under nominal conditions. Together, these results suggest that a small demonstration bank is particularly useful when the frozen policy already responds to the scene and the demonstrations can supply a correction that carries across nearby situations.

\renewcommand{\bibfont}{\footnotesize}
\setlength{\bibsep}{1.5pt plus 0.3ex}
\bibliographystyle{plainnat}
\bibliography{references}

\clearpage
\appendices

\section{Proofs and Analytical Remarks}
\label{app:proofs}

\subsection{Proof of Proposition~\ref{prop:transfer}}
\begin{proof}
\emph{(1) Two-term decomposition.} Substituting $c(o_q) = a^*(o_q) - F_{\epsilon_*}(o_q)$ into Eq.~\eqref{eq:end} at $\lambda=1$ and adding and subtracting $c(o_{\mathrm{ref}})$ yields the exact identity (requiring no differentiability)
\begin{align*}
  \widehat{a}_{\mathrm{end}}(o_q) - a^*(o_q)
  &= -\big(c(o_q) - c(o_{\mathrm{ref}})\big) \\
  &\quad + \Big(\sum_{i\in\mathcal{N}_K(q)} w_i(o_q)\,c_i - c(o_{\mathrm{ref}})\Big).
\end{align*}
Applying the triangle inequality gives Eq.~\eqref{eq:bound}. At $o_q=o_{\mathrm{ref}}$, $\mathcal{E}_{\mathrm{Jac}}=0$. If $\mathcal{N}_K(q)\subset\mathcal{U}$, non-negativity and $\sum_i w_i(o_q)=1$ together with the uniform Lipschitz bound $L_c$ on $\mathcal{U}$ give $\mathcal{E}_{\mathrm{key}} \le \sum_i w_i(o_q)\|c(o_i)-c(o_{\mathrm{ref}})\| \le L_c R_{\mathrm{supp}}(q)$.

\emph{(2) First-order comparison.} For $\widehat{a}_{\mathrm{VINN}}(o_q)=\sum_{i\in\mathcal{N}_K(q)} w_i(o_q)a_i$ with $\mathcal{N}_K(q)\subset\mathcal{U}$, writing
\begin{align*}
  \widehat{a}_{\mathrm{VINN}}(o_q) - a^*(o_q)
  &= \sum_{i\in\mathcal{N}_K(q)} w_i(o_q)\big(a^*(o_i)-a^*(o_{\mathrm{ref}})\big) \\
  &\quad - \big(a^*(\mathcal{T}_\delta(o_{\mathrm{ref}})) - a^*(o_{\mathrm{ref}})\big),
\end{align*}
bounding the first term by $L_a R_{\mathrm{supp}}(q)$, expanding the locally Lipschitz-derivative composite map $a^*(\mathcal{T}_\delta(o_{\mathrm{ref}})) - a^*(o_{\mathrm{ref}}) = \nabla_\delta a^*(o_{\mathrm{ref}})\delta + \mathcal{O}(\|\delta\|^2)$, and applying the reverse triangle inequality gives $\|\widehat{a}_{\mathrm{VINN}}(o_q) - a^*(o_q)\| \ge \|\nabla_\delta a^*(o_{\mathrm{ref}})\delta\| - L_a R_{\mathrm{supp}}(q) - \mathcal{O}(\|\delta\|^2)$. Expanding $c(\mathcal{T}_\delta(o_{\mathrm{ref}})) - c(o_{\mathrm{ref}})$ similarly gives $\mathcal{E}_{\mathrm{Jac}}(\mathcal{T}_\delta(o_{\mathrm{ref}}), o_{\mathrm{ref}}) = \|(\nabla_\delta F_{\epsilon_*}(o_{\mathrm{ref}}) - \nabla_\delta a^*(o_{\mathrm{ref}}))\delta\| + \mathcal{O}(\|\delta\|^2)$. Letting $g_\theta := \nabla_\delta F_{\epsilon_*}(o_{\mathrm{ref}})\hat{\delta}$ and $g_* := \nabla_\delta a^*(o_{\mathrm{ref}})\hat{\delta}$, we have $\|g_\theta - g_*\|^2 - \|g_*\|^2 = \|g_\theta\|^2 - 2\langle g_\theta, g_*\rangle < 0 \iff \langle g_\theta, g_*\rangle > \frac{1}{2}\|g_\theta\|^2$, which is Eq.~\eqref{eq:covariant_cond}.
\end{proof}

\subsection{Proof of Proposition~\ref{prop:rvs}}
\begin{proof}
\emph{(1) Affine-bridge equivalence.} Under $v_\theta(x,t\mid o)=(x-A(o))/t$, since $h/t_k = 1/k$, the base recursion $x_{k-1}^{\mathrm{base}}(o) = x_k^{\mathrm{base}}(o) - h\,v_\theta(x_k^{\mathrm{base}}(o), t_k\mid o)$ becomes $x_{k-1}^{\mathrm{base}}(o) = \frac{k-1}{k}x_k^{\mathrm{base}}(o) + \frac{1}{k}A(o)$. Induction from $x_N^{\mathrm{base}}=\epsilon_*$ gives $x_k^{\mathrm{base}}(o) = \frac{k}{N}\epsilon_* + (1-\frac{k}{N})A(o)$, hence $F_{\epsilon_*}(o) = A(o)$ and $c_i = a_i - A(o_i)$. Evaluating $v_\theta$ along $b_i(t_k) = a_i + t_k(\epsilon_* - a_i)$ gives $v_\theta(b_i(t_k),t_k\mid o_i) = (\epsilon_*-a_i) + (a_i-A(o_i))/t_k = u_i + c_i/t_k$, so $\Delta v_{i,k} = -c_i/t_k$. Substituting into Eq.~\eqref{eq:rvs_step} with $\bar{c}:=\sum_i w_i c_i$ yields $x_{k-1}^{\mathrm{RVS}} = x_k^{\mathrm{RVS}} - \frac{1}{k}(x_k^{\mathrm{RVS}} - [A(o_q)+\lambda\bar{c}])$, which matches the base recursion with target $\widetilde{A}(o_q)=A(o_q)+\lambda\bar{c}$. Induction immediately yields $x_0^{\mathrm{RVS}}(o_q)=A(o_q)+\lambda\bar{c}=\widehat{a}_{\mathrm{end}}(o_q)$.

\emph{(2) General $C^1$ path-coupled difference.} Telescoping the base recursion gives $\epsilon_* = F_{\epsilon_*}(o) + h\sum_{k=1}^N v_\theta(x_k^{\mathrm{base}}(o),t_k\mid o)$. Using $Nh=1$ and $u_i=\epsilon_*-a_i$, summing Eq.~\eqref{eq:rvs_bank} gives
\begin{align*}
  -h\sum_{k=1}^N \Delta v_{i,k}
  &= (a_i - \epsilon_*) + h\sum_{k=1}^N v_\theta(b_i(t_k),t_k\mid o_i) \\
  &= c_i + h\sum_{k=1}^N \Big[v_\theta(b_i(t_k),t_k\mid o_i) \\
  &\qquad\qquad\quad - v_\theta(x_{i,k}^{\mathrm{base}}(o_i),t_k\mid o_i)\Big].
\end{align*}
Telescoping Eq.~\eqref{eq:rvs_step} from $x_N^{\mathrm{RVS}}=\epsilon_*$, substituting $\epsilon_* = F_{\epsilon_*}(o_q)+h\sum_{k=1}^N v_\theta(x_k^{\mathrm{base}}(o_q),t_k\mid o_q)$ and the sum above, and applying the fundamental theorem of calculus $v_\theta(y,t_k\mid o)-v_\theta(x,t_k\mid o) = \big(\int_0^1 \nabla_x v_\theta(x+s(y-x),t_k\mid o)\,ds\big)(y-x)$ yields Eq.~\eqref{eq:path_diff}.
\end{proof}

\subsection{Analytical 2-Step Illustration: Path Re-Conditioning Without Contraction}
Consider a 1D system with target shift $p\in\mathbb{R}$, expert target $a^*(p)=1+p$ (nominal demonstration at $p=0$ has $a^*(0)=1$), start $\epsilon_*=0$, and $N=2$ Euler steps ($h=1/2$, $t_2=1, t_1=1/2$) under $v_\theta(x,1\mid p)=0$ and $v_\theta(x,1/2\mid p)=-4px$. Here the state Jacobian $\partial_x v_\theta=-4p$ is constant in $x$ for fixed $p$, while the observation sensitivity $\partial_p v_\theta=-4x$ vanishes at $x=0$ and equals $-2$ at $x=1/2$:
\begin{itemize}
  \item \textbf{Base-Flow} remains in the deadzone $x_2=x_1=x_0=0$.
  \item \textbf{Res-Act} caches $c=1$ at $p=0$ and outputs $\widehat{a}_{\mathrm{end}}(p)=0+1=\mathbf{1}$, missing the shift $p$ entirely.
  \item \textbf{RVS} caches $\Delta v_2=\Delta v_1=-1$ along $b(t)=1-t$. Under shift $p$, step 1 moves $x_1^{\mathrm{RVS}}=0-\frac{1}{2}(0-1)=\mathbf{1/2}$ out of the deadzone, activating $v_\theta(1/2,1/2\mid p)=-2p$ at step 2 to recover $x_0^{\mathrm{RVS}}(p)=\frac{1}{2}-\frac{1}{2}(-2p-1)=\mathbf{1+p}=a^*(p)$.
\end{itemize}
Notably, the step-2 state derivative is $1 - h\partial_x v_\theta = 1+2p > 1$ for $p>0$: \emph{mid-trajectory residual injection can activate live observation response even when subsequent dynamics are locally expanding rather than contracting} (conversely, if the base coupling had opposite sign $+4px$, RVS would yield $1-p$; when trajectories instead enter locally $\alpha_j$-monotone regions with $\mathrm{sym}(\nabla_x v_\theta)\succeq \alpha_j I \succ 0$ and $h < 2\alpha_j/L_j^2$, linear step factors additionally contract by $\|I - h\nabla_x v_\theta\|_2 \le \sqrt{1-2h\alpha_j+h^2 L_j^2}<1$).

\subsection{Curvature-Remainder Remark on Latent-Noise Inversion (Noise-Inv)}
Unlike RVS, \textbf{Noise-Inv} numerically solves for latents $\hat{z}_{0,i}$ satisfying $F_{o_i}(\hat{z}_{0,i})\approx a_i$ ($7\times$ offline NFE) and decodes $F_{o_q}(\bar{z}_0)$ from $\bar{z}_0 = \sum_{i\in\mathcal{N}_K(q)} w_i \hat{z}_{0,i}$. For any $C^2$ vector-valued decoder $F_{o_q}$ and $d_i := \hat{z}_{0,i} - \bar{z}_0$ ($\sum_i w_i d_i = 0$), the exact second-order Taylor formula with integral remainder gives
\begin{align}
  F_{o_q}(\bar{z}_0) &- \sum_{i\in\mathcal{N}_K(q)} w_i F_{o_q}(\hat{z}_{0,i}) \nonumber\\
  &= -\sum_{i\in\mathcal{N}_K(q)} w_i \int_0^1 (1-s)\,D^2 F_{o_q}(\bar{z}_0 + s d_i)[d_i, d_i]\,ds,
  \label{eq:jensen_gap}
\end{align}
whose norm is bounded by $\frac{M}{2}\sum_i w_i\|d_i\|^2$ when $\|D^2 F_{o_q}\|_{\mathrm{op}}\le M$ along $[\bar{z}_0,\hat{z}_{0,i}]$. Decoding averaged latents across curved flow regions can therefore deviate from the weighted average of decoded neighbors. Empirically, Table~\ref{tab:main} reports a $+6.30$\,pp $[+2.22,+10.19]$ gap between the complete RVS and Noise-Inv pipelines at $7\times$ fewer offline NFE, though this end-to-end difference cannot be attributed solely to avoiding inversion.

\section{OOD-Plus Benchmark and Baseline Details}
\label{app:protocol}

Table~\ref{tab:ood_spec} lists the calibrated perturbation parameters for all nine OOD-Plus axes evaluated across the six unseen LIBERO-90 tasks (\emph{In-Prior}: \texttt{029}, \texttt{060}, \texttt{079}; \emph{Out-of-Prior}: \texttt{008}, \texttt{058}, \texttt{071}). All eight compared methods share identical settled initial states (verified by SHA-256) and per-step sensor noise seeds.

\begin{table}[!ht]
\centering
\caption{Calibrated perturbation parameters for the nine OOD-Plus evaluation axes.}
\label{tab:ood_spec}
\scriptsize
\setlength{\tabcolsep}{3.5pt}
\begin{tabular}{@{}lp{2.8in}@{}}
\toprule
Axis & Perturbation Specification \\
\midrule
\textbf{Goal} & Target container/drawer shifted $8.0$\,cm along collision-free axis \\
\textbf{Clut} & 3 unseen non-blocking distractor objects ($\ge 14$\,cm corridor clearance) \\
\textbf{View} & External camera $+8^\circ$ azimuth, $+3^\circ$ elevation, $1.20\times$ distance, $62^\circ$ FOV \\
\textbf{Pose} & Deterministic 7-DoF joint shift ($0.625\times$ calibrated vector, $|\Delta q_j|\le 0.18$\,rad) \\
\textbf{Lang} & 6 deterministic synonymous instruction rewrites (identical physics/RGB) \\
\textbf{Light} & Asymmetric warm-dim directional lighting and shadow/headlight shift \\
\textbf{Tex} & Deterministic table, wall, and floor material texture replacement \\
\textbf{Sens} & Defocus blur ($\sigma=1.8$), Gaussian readout noise ($\sigma=12$), haze ($0.88x+22$) \\
\textbf{Comp} & $6$\,cm object shift + 3 distractors + $0.6\times$ viewpoint and lighting shifts \\
\bottomrule
\end{tabular}
\end{table}

\paragraph{Baseline specifications}
\textbf{Abs-Vel} blends $v_\theta(x_k, t_k\mid o_q)$ with $(x_k - a_{\mathrm{ret}}(o_q))/t_k$ using a similarity-calibrated weight $\gamma_k \in [0.3, 0.9]$ (calibrated on offline validation top-1 similarity quantiles without closed-loop tuning). \textbf{Noise-Inv} solves for per-window initial noise via Per-step Fixed-Point ODE inversion (10 denoising steps $\times$ 5 fixed-point iterations/step = 50 main-loop NFE/window, plus verification/replay NFE) and averages retrieved latents with the identical top-$5$ ($\tau=0.02$) weights. \textbf{LoRA-Dual} fine-tunes low-rank adapters on both the VLM language tower ($r=16$) and action expert ($r=32$, 49.99M trainable parameters), while \textbf{LoRA-AE} adapts only action-expert MLPs ($r=32$, 8.85M parameters); both train for 300 updates per task on the identical 3 demonstrations (batch size 16, cosine LR $10^{-4}\to 10^{-5}$ with 30-step warmup).

\end{document}